# From Model Performance to Clinical Value in Medical Artificial Intelligence

Yaowei Guo[1†], Wen Jun Lee[1†], Ziyang Zhang[1], Raye Chen-Hua Yeow[1*]

[1] Department of Biomedical Engineering, National University of Singapore, Singapore

[†] These authors contributed equally to this work.

[*] Correspondence to Raye Chen-Hua Yeow (rayeow@nus.edu.sg).

## Abstract

Medical artificial intelligence encompasses predictive, generative, agentic, embodied, and drug-discovery systems with distinct outputs and clinical implications. We propose a claim-matched evaluation framework linking AI outputs and intended uses to five evidence dimensions: technical validity, external validity, workflow validity, clinical or experimental utility, and lifecycle validity. By distinguishing benchmark performance from real-world value, this framework provides a unified approach to evaluating clinical translation across diverse medical AI systems.

## Introduction

Medical AI is no longer a single field organized around diagnosis from images. It now spans systems that classify studies, localize findings, delineate anatomy, reconstruct geometry, follow motion, generate clinical text, integrate images and language, execute digital tasks, control physical devices and propose therapeutic molecules. The expansion is scientifically productive, but it has also made the literature harder to compare. The same term, such as “foundation model” or “autonomous AI,” may describe systems with very different outputs, users and consequences.

Despite substantial advances in medical AI and the proliferation of model architectures, a persistent challenge remains in aligning claims of clinical utility with the evidence needed to substantiate them. Retrospective benchmark evaluations remain far more prevalent than prospective or randomized studies[1], despite evidence that high-performing models may fail to generalize across clinical sites, devices, patient populations, and workflows[2–4]. Conversely, narrowly defined AI systems can demonstrate meaningful clinical value without requiring broad general intelligence. Real-time polyp detection and autonomous diabetic-retinopathy screening exemplify how clearly defined AI capabilities can be prospectively evaluated within clinical workflows, providing evidence of their utility in specific healthcare settings[5,6].

This review asks a simple question: what evidence is needed for a particular AI output to support a particular medical claim? The answer depends on the complete model-workflow-use configuration: the model and version, the output, the people and tools that receive it, the action that follows, and the endpoint being claimed. This framing allows predictive, generative, agentic, embodied and molecular systems to be compared without pretending that they are technically equivalent. Rather than replacing existing reporting guidelines or evaluation standards, the proposed framework provides an integrated approach to aligning medical AI claims with appropriate evidence requirements across technical, clinical, experimental, and operational contexts.

## Five Propositions for Medical AI

We propose five guiding propositions that establish the conceptual foundations for claim-matched medical AI evaluation. These propositions distinguish technical capability from clinical benefit, define the model-workflow-use configuration as the unit of evaluation, and emphasize output-specific validation, system-level assessment, and experimental confirmation. Together, they provide a common basis for interpreting evidence across diverse medical AI applications.

### Proposition 1: Benchmark performance does not establish clinical benefit

Benchmarks provide evidence of model performance on predefined datasets and tasks but do not independently establish improvements in clinical decisions, patient outcomes, healthcare delivery, or drug development. The gap between technical performance and clinical benefit becomes increasingly consequential when model outputs interact with clinicians, interfaces, and downstream systems. For example, classification accuracy demonstrates the ability to distinguish predefined categories but does not establish clinical utility without evaluating how predictions influence decisions and outcomes. Evidence of clinical benefit therefore requires assessment of the complete pathway from model output to meaningful clinical action and impact.

### Proposition 2: The model-workflow-use configuration defines the unit of evaluation

Model architecture alone does not determine clinical risk, utility, or the level of evidence required. For example, a segmentation model directly integrated into radiotherapy planning may have greater clinical consequences than a large language model (LLM) generating editable clinical notes. However, the same LLM introduces substantially different risks when authorized to order investigations, communicate with patients, or modify electronic health records. Evaluation must therefore extend beyond the model itself to characterize the complete model-workflow-use configuration, including model version, clinical setting, intended users, inputs, outputs, interfaces, permitted actions, fallback mechanisms, and claimed endpoints[7–9]. This configuration, rather than model architecture in isolation, should define the intervention being evaluated.

## Proposition 3: Validation endpoints must match outputs and intended uses

Different predictive AI tasks, including classification, detection, segmentation, depth estimation, pose estimation, and tracking, generate distinct outputs with corresponding performance requirements and failure modes. Consequently, technical metrics are not interchangeable and cannot independently establish downstream clinical utility. For example, a high Dice similarity coefficient does not guarantee clinically acceptable radiotherapy planning, accurate frame-level detection does not ensure consistent object tracking over time, and reliable anatomical landmark estimation does not establish clinically meaningful changes in mobility. Robust evaluation must therefore align validation endpoints with both the characteristics of the AI output and its intended clinical application, extending beyond technical accuracy where downstream consequences are claimed.

## Proposition 4: Interactive AI requires system-level evaluation

The clinical impact of LLMs and vision-language models (VLMs) depends not only on generated content but also on prompts, interfaces, retrieval sources, user interactions, and opportunities for verification and correction. Agentic systems introduce additional risks through persistent memory, tool execution, and multi-step decision-making, while embodied AI extends these considerations to physical interactions and safety-critical control. Although factual accuracy and model-level performance remain essential, they are insufficient to establish the reliability or clinical utility of integrated systems. Evaluation must therefore encompass human-system interactions, error propagation, workload, automation overreliance, authorization boundaries, failure recovery, and downstream clinical consequences[7,10–12].

## Proposition 5: Drug-discovery claims require experimental validation

AI-driven virtual screening, biomolecular structure prediction, and molecular generation produce hypotheses that require different levels of experimental validation. Structural predictions warrant local or orthogonal confirmation when claims depend on specific molecular interactions, while candidate-prioritization claims require prospective synthesis and appropriately controlled biological testing. Claims of therapeutic potential require progressively stronger evidence, including selectivity, pharmacokinetics, toxicity, in vivo efficacy, and ultimately clinical evaluation where applicable. Importantly, successful experimental validation of an AI-generated or AI-prioritized candidate supports the specific discovery workflow investigated but does not independently establish broader improvements in drug-development productivity, accelerated translation, or the causal contribution of AI to clinical outcomes[13–17]. Experimental evidence must therefore remain proportionate to the scope and significance of the translational claim.

The major categories of medical AI systems, their representative outputs, intended uses, and corresponding validation needs are summarized in Fig. 1.

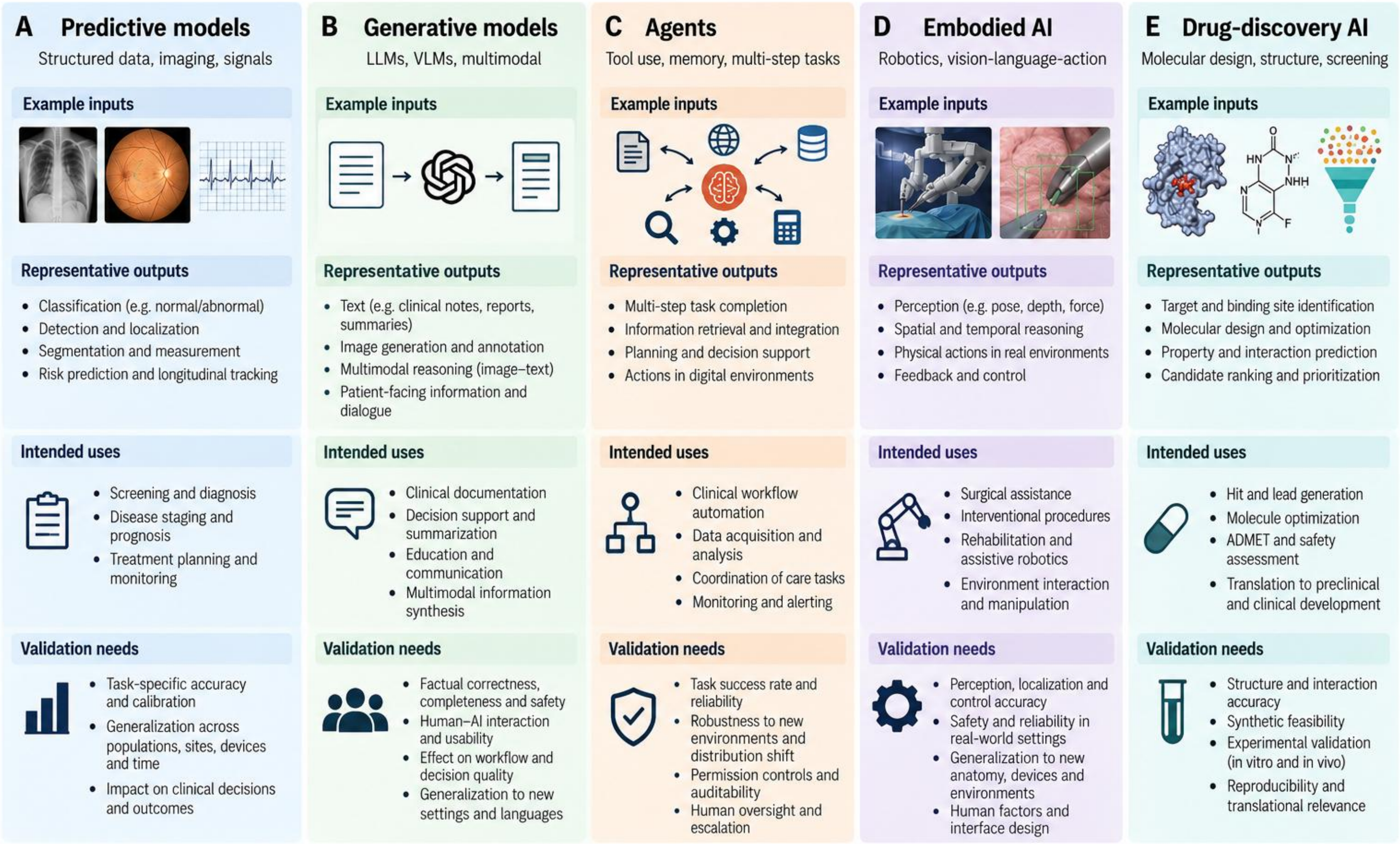

**Figure 1: Major categories of medical AI systems, their outputs, intended uses, and validation needs.** A, Predictive AI generates structured outputs from medical data, including classification, detection, segmentation, and longitudinal tracking. B, Generative AI produces text, images, and multimodal outputs. C, Agentic AI systems execute multistep tasks using tools in digital environments. D, Embodied AI systems perform physical actions in real-world settings. E, Drug-discovery AI generates and evaluates molecular hypotheses. Validation requirements should be matched to the specific outputs, intended uses, and downstream clinical or experimental consequences of each system.

# Predictive AI: From Technical Accuracy to Clinical Utility

Predictive medical AI encompasses a diverse range of computer vision tasks that generate distinct outputs, each with specific clinical applications, performance requirements, and potential failure modes. Rather than representing a hierarchy of technological sophistication, these tasks should be evaluated according to their intended use and downstream clinical consequences. Table 1 summarizes six major predictive vision tasks, highlighting their representative outputs, clinical applications, and key validation requirements.

## Classification and detection

Image classification assigns diagnostic labels or risk estimates to medical images, clinical studies, or individual patients. Technical evaluation should encompass discrimination, calibration, sensitivity and specificity at clinically relevant decision thresholds, and performance across patient subgroups. Large-scale retinal imaging studies have demonstrated the technical feasibility of AI-based disease classification, while prospective multicenter evaluations have established the potential for autonomous diabetic-retinopathy screening in primary care settings[6,18]. However, real-world effectiveness remains dependent on image acquisition quality, resource availability, and integration into local clinical workflows[3]. Similarly, external validation studies of chest radiographs have demonstrated how models may achieve strong internal performance by exploiting site-specific correlations that fail to generalize across healthcare institutions[4]. These findings underscore the importance of evaluating predictive models beyond retrospective benchmarks to establish their reliability and clinical utility across diverse deployment settings.

Object detection extends image-level classification by identifying and localizing discrete anatomical structures, pathological findings, or medical instruments. Technical performance is commonly assessed through metrics such as average precision and sensitivity at predefined false-positive rates. However, clinical utility also depends on whether localized outputs meaningfully influence clinician attention, decision-making, and subsequent actions. In colonoscopy, randomized clinical studies have demonstrated that real-time AI-assisted detection can improve polyp and adenoma detection rates[5,19], providing evidence of benefit for specific procedural endpoints. Nevertheless, improvements in detection performance should not be interpreted as direct evidence of reduced colorectal cancer mortality without appropriate longitudinal evaluation. Collectively, these examples highlight the importance of aligning claims of clinical benefit with the specific outcomes established through validation.

**Table 1: Predictive medical vision tasks, clinical applications, and validation requirements.** Six representative predictive AI tasks are compared according to their outputs, clinical applications, technical evaluation metrics, and downstream validation requirements.

| AI Task | Primary Output | Representative Clinical Applications | Technical Evaluation Metrics | Clinical and Translational Validation |
| --- | --- | --- | --- | --- |
| Image classification | Diagnostic label, probability, or risk score | Disease screening, diagnosis, and clinical triage | AUROC, sensitivity, specificity, calibration, and subgroup performance | External validation across populations and sites; evaluation at clinically relevant thresholds; impact on clinical decisions and patient outcomes |
| Object detection | Localized objects or findings, typically represented by bounding boxes or coordinates | Lesion identification, polyp detection, and surgical instrument localization | Average precision, sensitivity, localization accuracy, and false-positive rate | Detection performance under realistic conditions; clinician response to alerts; procedural effectiveness and downstream clinical outcomes |
| Image segmentation | Pixel- or voxel-level delineation of anatomical structures or pathology | Tumor delineation, organ contouring, radiotherapy planning, and quantitative imaging | Dice similarity coefficient, intersection over union, surface distance, and boundary error | Clinically acceptable contour accuracy; complete-case failure analysis; expert correction time; downstream planning and dosimetric impact |
| Depth estimation | Relative or metric depth maps and spatial geometry | Endoscopic reconstruction, surgical navigation, and spatial localization | Depth error, scale accuracy where applicable, temporal consistency, and robustness | Stability under camera motion, tissue deformation, and image artifacts; accuracy of downstream spatial measurements; navigation or control safety when applicable |

| AI Task | Primary Output | Representative Clinical Applications | Technical Evaluation Metrics | Clinical and Translational Validation |
| --- | --- | --- | --- | --- |
| Pose estimation | Anatomical landmarks, joint positions, orientation, or movement kinematics | Gait analysis, rehabilitation assessment, functional monitoring, and surgical instrument pose estimation | Landmark error, joint-angle agreement, repeatability, and temporal consistency | Agreement with appropriate reference measurements; test–retest reliability; responsiveness to meaningful change; generalizability across patients and acquisition conditions |
| Object tracking | Temporally associated object identities and trajectories | Surgical instrument tracking, procedural workflow analysis, and longitudinal motion monitoring | Identity switches, identity consistency, trajectory accuracy, fragmentation, and latency | Robustness to occlusion and re-entry; sustained identity preservation; reliability of downstream alerts; prospective workflow utility and safety |

*Technical metrics characterize model performance but do not independently establish clinical benefit. Validation should extend to the reliability of model outputs, their integration into clinical workflows, and their impact on clinically meaningful outcomes, as appropriate to the intended use[4–6,20–23].*

## Segmentation

Image segmentation enables pixel- or voxel-level delineation of anatomical structures and pathological regions, supporting applications such as quantitative imaging, surgical planning, and radiotherapy. Advances in deep learning architectures, including U-Net, nnU-Net, and prompt-based medical segmentation models, have substantially improved segmentation capabilities across diverse medical imaging tasks[24–26]. However, conventional overlap metrics alone are insufficient to establish clinical utility, particularly when localized boundary errors may have significant downstream consequences. In radiotherapy planning, for example, validation should extend beyond geometric agreement to encompass boundary accuracy, clinically consequential segmentation failures, expert correction time, treatment-plan acceptability, and dosimetric impact[20,27,28]. These considerations highlight the importance of evaluating segmentation performance within its intended clinical workflow, where the consequences of anatomical delineation errors ultimately determine clinical relevance.

## Depth estimation, pose estimation and tracking

Depth estimation reconstructs relative or metric spatial geometry from medical images, supporting applications such as three-dimensional reconstruction, surgical navigation, and image-guided interventions. In endoscopic environments, estimation accuracy is particularly sensitive to camera calibration, motion, tissue deformation, fluids, smoke, and specular reflections[21,29–31]. Robust validation should therefore encompass geometric accuracy, temporal consistency, and performance under clinically realistic perturbations. For applications involving spatial navigation or robotic control, additional evaluation of metric-scale accuracy, spatial reliability, and downstream safety is essential to substantiate claims of clinical utility.

Pose estimation identifies anatomical landmarks, body configurations, and instrument orientations to characterize movement and spatial relationships. Single-camera approaches have demonstrated the potential for accessible quantitative movement analysis, including gait assessment and clinical motion monitoring[22,32,33]. However, accurate landmark localization does not necessarily translate into clinically valid movement measurements. Evaluation should therefore encompass agreement with appropriate reference standards, test–retest reliability, responsiveness to clinically meaningful changes, and generalizability across patient characteristics, camera viewpoints, devices, and clinical environments. Importantly, measurement accuracy and the ability to detect meaningful functional changes represent distinct validation objectives that require separate evidence.

Object tracking maintains the identities and trajectories of objects across successive frames, enabling applications such as surgical instrument monitoring, procedural workflow analysis, and longitudinal movement assessment. Tracking performance can deteriorate through identity switches, trajectory fragmentation, occlusion, and object re-entry, with surgical tracking datasets providing benchmarks for quantifying these failure modes[23,34]. However, strong frame-level detection performance does not guarantee consistent identity preservation throughout a sequence. Evaluation should therefore incorporate temporal identity consistency, trajectory continuity, and robustness under realistic procedural conditions. Where tracking informs automated alerts or safety-critical decisions, prospective assessment is additionally needed to establish its contribution to workflow effectiveness and patient safety.

## Integrated predictive pipelines and error propagation

Integrating predictive AI modules into clinical pipelines introduces risks of error propagation that may compromise overall system reliability despite strong component-level performance. For example, missed detections can undermine subsequent pose estimation, depth inaccuracies can distort spatial localization, and tracking failures can propagate incorrect object identities. Consequently, validation should extend beyond individual model metrics to assess end-to-end performance, error propagation, and robustness under clinically realistic conditions. Appropriate safeguards, including input-quality checks, uncertainty-aware abstention, human verification, safe-stop mechanisms, and recovery procedures, should be incorporated according to the intended clinical use.

## Data representativeness, decision thresholds, and deployment

The reliability of predictive AI models depends not merely on dataset size but also on how well the data represent the intended patient population, acquisition conditions, disease prevalence, clinical spectrum, and decision-making context[35,36]. Inappropriate data partitioning, such as random image-level splitting that allows repeated examinations or near-duplicate images from the same patient to appear across training and test sets, can inflate apparent generalizability[36]. Temporal and multisite validation provide stronger assessments of model robustness by capturing variations in clinical practices, imaging devices, and patient characteristics. External validation should also transparently report excluded, unreadable, or quality-rejected cases to avoid overestimating performance based on selectively retained data[2–4].

Decision thresholds further determine how predictive outputs translate into clinical actions. Thresholds optimized solely for statistical performance may be inappropriate when false-negative predictions delay treatment or false-positive findings trigger unnecessary investigations. Evaluation should therefore incorporate calibration, decision-curve analysis where appropriate, and threshold-specific sensitivity, specificity, and predictive values that reflect the intended clinical setting and disease prevalence. For detection and segmentation tasks, aggregate performance metrics should be complemented by complete-case assessments, failure frequencies, case-level performance distributions, and clinically interpretable error categories, as high average accuracy may conceal infrequent but consequential failures[37].

Clinical deployment introduces additional complexities as AI-assisted decisions may alter patient selection, diagnostic practices, documentation, and subsequent data collection, potentially creating feedback loops that affect model performance. Whenever feasible, silent prospective evaluation should precede clinician-assisted deployment to establish performance under real-world conditions[3,7]. Subsequent implementation studies should assess clinician adoption, agreement and override patterns, workflow efficiency, downstream investigations, and unresolved cases alongside technical reliability. Ultimately, predictive AI performance should be understood as context-dependent, requiring validation within a defined population, decision threshold, clinical workflow, and deployment period rather than being attributed to the model in isolation.

## Generative AI: From Model Outputs to Clinical Performance

Foundation models, generative models, and multimodal systems represent overlapping model capabilities that may support prediction, content generation, and clinical decision support, depending on their implementation. Foundation models are broadly pretrained systems that can be adapted to diverse downstream tasks[38]. LLMs support clinical question-answering, medical record summarization, and documentation, while VLMs integrate visual and textual information for multimodal interpretation, reporting, and clinical decision support. Depending on their implementation, language models may perform predictive tasks[39], generate clinician-editable content, or operate as components of tool-using agents[9]. Consequently, clinical evaluation should be guided by the intended application and operational context rather than model architecture or classification alone.

### Foundation models, LLMs, and VLMs

Despite substantial advances in generative AI, strong benchmark performance does not necessarily translate into clinical competence. Medical question-answering benchmarks demonstrate considerable clinical knowledge while revealing persistent limitations in factual accuracy, reasoning, bias, and safety[40]. Sequential clinical simulations further expose weaknesses in information gathering and decision-making that may remain undetected in static evaluations where relevant information is provided upfront[41]. Although conversational evaluations enable systematic comparisons under controlled conditions, they cannot fully reproduce physical examinations, clinical workflows, or the consequences of real-world medical decisions[7,42]. These limitations highlight the importance of progressing from isolated benchmark evaluations toward assessments of interactive clinical performance.

Randomized studies of LLM-assisted clinical reasoning further demonstrate the importance of evaluating the complete human-AI configuration. One trial reported no statistically significant improvement in physicians' diagnostic reasoning with access to GPT-4[11], whereas another demonstrated modest improvements in clinical management reasoning, accompanied by increased task completion time[12]. Rather than suggesting uniform effectiveness or limitations across LLM applications, these contrasting findings highlight how clinical utility depends on the specific task, user expertise, interface design, comparator, evaluation endpoints, and workflow demands. Accordingly, assessments of LLM-assisted care should consider both decision quality and operational efficiency to determine whether observed performance gains translate into meaningful clinical value.

Multimodal capabilities introduce additional opportunities but do not inherently guarantee that model outputs are accurately grounded in the information provided. Biomedical VLMs have demonstrated promising capabilities across image-text tasks and diverse medical applications[43,44]. Nevertheless, fluent descriptions or apparently accurate interpretations may reflect learned linguistic associations rather than faithful utilization of visual evidence[45]. Robust evaluation should therefore incorporate visual localization, modality ablation, and deliberately conflicting image-text inputs to determine whether predictions genuinely depend on relevant visual information. External validation across datasets, clinical settings, and patient populations is also essential to establish the generalizability of these capabilities. Ultimately, multimodal clinical competence should be demonstrated through verifiable evidence of appropriate information integration, rather than inferred from the mere availability of multiple input modalities.

## From response accuracy to clinical workflow performance

The clinical utility of generative AI requires evaluation at two complementary levels: output quality and workflow performance. Output quality encompasses factual accuracy, completeness, citation fidelity, uncertainty communication, harmful content, and consistency across prompt variations. Workflow performance assesses how effectively users identify and correct errors, make clinical decisions, manage time, communicate information, and maintain accountability. Importantly, these dimensions may diverge. An apparently accurate clinical draft may introduce risk if subtle errors escape detection, whereas an imperfect summary may remain useful when its content is systematically verified against source records. Evaluation should therefore quantify both model-generated errors and residual errors following human review.

The choice of comparator is equally important in establishing clinical utility. Comparing LLM-assisted performance with unaided clinicians evaluates augmentation, whereas comparison with specialist teams may inform claims of substitution or equivalence. Comparisons between prompting strategies primarily assess interface optimization. Studies should therefore prespecify their intended claims and evaluate relevant outcomes, including editing time, information-seeking behavior, reliance, disagreement, and escalation. Contrasting randomized findings in diagnostic and management reasoning further demonstrate that accuracy alone provides an incomplete assessment without considering interaction and time costs[11,12]. Modest performance improvements accompanied by substantial additional time may be valuable for complex clinical decisions but impractical in high-volume healthcare settings.

Retrieval-augmented generation introduces additional considerations for evidence reliability. Although retrieval can improve access to supporting information, it does not guarantee that cited sources are authoritative, current, or accurately represented[46]. Evaluation should distinguish retrieval failures, reasoning errors, and unsupported generation, while assessing system behavior when source documents are missing, conflicting, or outdated. The extent to which clinicians verify and appropriately use retrieved evidence should also be examined to establish its contribution to decision quality.

Finally, continuous model development presents challenges for reproducibility and longitudinal validity. A deployed generative AI system encompasses not only the underlying model but also its version, system prompts, retrieval infrastructure, tool configurations, user interface, and safety mechanisms. Changes to any component may alter system behavior, even when the product identity remains unchanged.

Studies should therefore document system configurations, maintain standardized evaluation sets, repeat predefined sentinel tests following updates, and establish criteria for revalidation. Version-specific reporting is essential because the complete operational configuration defines the intervention being evaluated[8,9].

Table 2 summarizes generative, agentic, embodied, and drug-discovery AI systems according to their intended roles, principal failure modes, and corresponding validation requirements, emphasizing clinical function rather than architectural classification.

**Table 2: Generative, agentic, embodied, and drug-discovery AI: applications, failure modes, and validation requirements.** The table compares representative AI applications, principal failure modes, and recommended validation endpoints. These categories describe intended functions rather than mutually exclusive architectures, and validation requirements should reflect the specific implementation, clinical or experimental context, and associated consequences.

| AI system | Representative applications | Principal failure modes | Recommended validation endpoints |
| --- | --- | --- | --- |
| Large language models (LLMs) | Clinical documentation, medical summarization, question-answering, and decision support | Factual inaccuracies, omissions, unsupported claims, and automation overreliance | Factual accuracy, completeness, residual errors after clinician review, correction time, decision quality, and workflow efficiency |
| Vision-language models (VLMs) | Multimodal clinical interpretation, image-text reporting, and visual question-answering | Inaccurate visual grounding, modality shortcuts, hallucinated findings, and failure under conflicting inputs | Grounding accuracy, localization, modality ablation, image-text consistency, and external generalizability |
| Digital AI agents | Multistep clinical workflows, information retrieval, documentation, and authorized tool execution | Error propagation, unauthorized actions, persistent memory errors, and failure to recover | End-to-end task completion, permission compliance, auditability, error recovery, human intervention frequency, and workflow impact |
| Embodied AI and vision-language-action (VLA) systems | Robotic assistance, instrument manipulation, shared control, and bounded autonomous execution | Perception-control errors, unsafe trajectories, excessive force, latency, and control failures | Task completion, trajectory and force accuracy, robustness under perturbations, override effectiveness, emergency-stop performance, and recovery reliability |
| Drug-discovery AI | Target identification, structure prediction, virtual screening, molecular generation, and candidate prioritization | Inaccurate structural predictions, unsynthesizable candidates, biological inactivity, and poor experimental translation | Structural confirmation where required, prospective synthesis, blinded biological assays, selectivity, pharmacokinetics, toxicity, and appropriate preclinical or clinical evidence |

*A single foundation model may support multiple functions, including prediction, generation, and agentic control. The listed validation endpoints are illustrative rather than exhaustive and should be matched to the system's intended use[9,10,15,38,47,48].*

# Agentic and Embodied AI: Autonomy, Safety, and Validation

Agentic and embodied AI extend medical AI beyond prediction and content generation toward autonomous digital and physical actions. These capabilities introduce distinct challenges in operational reliability, human oversight, and safety, requiring validation of complete action sequences and their downstream consequences[9,10,47].

## Digital agents, embodied AI, and vision-language-action systems

Unlike conventional text generators, AI agents can plan and execute multistep tasks through memory, retrieval, and tool integration. These capabilities introduce persistent risks, as errors may propagate across decisions or trigger consequential actions. Evaluation should therefore assess long-horizon task completion, unauthorized actions, undetected failures, auditability, termination conditions, rollback, and recovery from corrupted inputs[9,10]. Successful responses alone do not establish reliable execution of clinical workflows.

Embodied AI extends these capabilities to physical environments, introducing additional safety considerations associated with sensing, decision-making, and robotic control. The degree of autonomy should be explicitly defined, ranging from perception and decision support to shared control and bounded closed-loop execution. Although learning-based sensing and control can enhance robotic capabilities, improvements in individual components do not independently demonstrate integrated autonomy or clinical effectiveness[49,50]. Before patient exposure, claims involving autonomous physical actions should be supported by simulation and appropriate preclinical testing, including assessments of trajectory accuracy, force limits, response latency, human override, and safe-stop performance.

Medical vision-language-action (VLA) systems represent an emerging direction toward integrating multimodal perception, language-based reasoning, and physical action. Advances in surgical foundation models highlight their potential, although limited training data, deformable anatomy, hardware variability, and simulation-to-reality discrepancies remain substantial translational challenges[47,51]. Importantly, combining vision, language, and action capabilities does not inherently establish reliable clinical autonomy. Near-term evaluation should therefore prioritize staged, supervised testing within clearly defined operating conditions, with explicit safety constraints, intervention thresholds, and fallback mechanisms.

## Safety and reliability of action-oriented systems

Systems capable of executing actions require additional evidence because errors may propagate beyond individual responses and directly affect clinical processes or patient safety. Digital agents may initiate orders, modify electronic health records, or communicate with patients, whereas embodied systems may manipulate instruments or apply physical forces. Safety evaluation should begin by defining the operational boundaries, including eligible patients, authorized tools, permitted actions, execution duration, supervision requirements, and conditions requiring abstention or termination. Access controls should follow least-privilege principles, with distinct permissions for reading, drafting, committing, and executing actions. Comprehensive audit trails should enable reconstruction of system observations, intermediate decisions, tool interactions, human overrides, and final outcomes.

Evaluation should emphasize complete execution trajectories rather than isolated actions, as early errors may either be corrected or amplified through subsequent decisions. Relevant endpoints include successful task completion without unauthorized actions, unnecessary interventions, cumulative delays, recovery from corrupted memory or retrieved information, and the frequency of required human intervention. Robustness testing should incorporate ambiguous instructions, unavailable tools, conflicting clinical records, interrupted connectivity, and outdated system states. Demonstrating reliable recovery and appropriate abstention under these conditions may provide stronger evidence of operational safety than performance under idealized testing scenarios[9,10].

For embodied AI, software validation must be complemented by physical testing that reflects the complexities of clinical environments. Although simulation facilitates systematic evaluation of rare or hazardous events, factors such as tissue deformation, sensor contamination, mechanical backlash, and communication latency necessitate appropriate benchtop, cadaveric, or other preclinical assessments. Validation should prespecify acceptable force and trajectory limits, collision-avoidance performance, emergency-stop response times, and stability following intervention. Human factors are equally critical, as supervisors must recognize system limitations and retain sufficient situational awareness and authority to intervene effectively. Ultimately, robotic autonomy should be characterized by the specific task, environment, and operating constraints under which it has been demonstrated, rather than presented as an unrestricted attribute of the system[47].

## AI in Drug Discovery: From Computational Prediction to Experimental Validation

Artificial intelligence is increasingly applied across the drug-discovery pipeline, encompassing target identification, biomolecular structure prediction, virtual screening, molecular generation, retrosynthesis, and clinical trial design. These applications collectively support iterative design–make–test cycles rather than representing a single model architecture or methodology. Structure prediction models can improve understanding of biomolecular interactions and inform therapeutic hypotheses, although high-confidence global structures may still contain inaccuracies in ligand binding poses[48,52]. Similarly, molecular generation models may identify computationally promising candidates whose predicted properties do not necessarily translate into synthetic feasibility or biological activity.

### AI-enabled discovery and experimental validation

Prospective experimental validation is essential for establishing translational relevance beyond computational performance[13]. For example, AI-assisted identification of the antibiotic candidate halicin was followed by laboratory validation and in vivo testing, while RFdiffusion-generated protein designs underwent experimental evaluation across selected protein-design tasks[15,53]. These studies demonstrate the potential of AI to generate experimentally validated molecular candidates and designs. However, successful validation of individual candidates or workflows does not establish clinical efficacy or broader improvements in drug-discovery productivity.

Clinical translation introduces further challenges in determining the specific contribution of AI to therapeutic development. Rentosertib provides an illustrative example of AI-supported target identification and molecular development progressing through preclinical investigation and early clinical evaluation[16,17]. Nevertheless, therapeutic outcomes reflect multiple interconnected processes, including medicinal chemistry, candidate optimization, preclinical testing, trial design, and clinical development. Establishing the incremental value attributable to AI therefore requires appropriate comparisons with conventional approaches and consideration of both successful and unsuccessful development programs[13,14].

Beyond translational performance, AI-enabled drug discovery also raises important dual-use considerations. Studies have demonstrated that reversing molecular optimization objectives can favor the generation of compounds with predicted toxic properties, highlighting potential risks even before experimental or clinical application[54]. Responsible implementation should therefore incorporate appropriate safeguards governing model access, synthesis requests, experimental oversight, and incident monitoring alongside scientific validation.

## Evaluating acceleration, novelty, and AI attribution

Claims that AI accelerates drug discovery require clearly defined comparators and measurable development outcomes. Calendar time alone is an insufficient indicator because differences in staffing, parallel synthesis capacity, assay throughput, and prior knowledge can substantially influence development timelines. More informative measures include time and cost per experimentally confirmed hit, numbers of synthesized candidates per lead, stage-specific success rates, chemical diversity, selectivity, and candidate attrition. Prospective studies should prespecify model-assisted selection criteria and transparently report all nominated candidates, including unsuccessful outcomes. Such practices reduce selective reporting and enable more reliable assessments of discovery efficiency and platform-level productivity[13,14].

Novelty should likewise be evaluated across distinct dimensions rather than inferred solely from computational similarity metrics. A generated molecule may differ structurally from training compounds while retaining established scaffolds, mechanisms, or medicinal chemistry strategies. Evaluation should therefore distinguish structural, mechanistic, and therapeutic novelty, supported by experimental confirmation of synthesis, biological activity, and relevant safety characteristics. For structure prediction, global model confidence should not replace localized assessment of binding interfaces. Where specific molecular interactions underpin the proposed mechanism, experimental structures, mutagenesis, or complementary biophysical assays are needed to substantiate the prediction[48,52].

Attribution becomes increasingly complex as AI-generated hypotheses progress through multidisciplinary drug-development workflows. Human expertise in target selection, assay development, medicinal chemistry, toxicology, manufacturing, and clinical strategy contributes substantially to eventual therapeutic outcomes. Consequently, successful clinical evaluation of a drug does not independently quantify the incremental contribution of AI. Stronger attribution requires clearly defined counterfactual workflows, documentation of human and computational contributions, and comparative evaluation of discovery portfolios or prospectively assigned programs where feasible. Claims should therefore distinguish whether AI generated, prioritized, optimized, or otherwise supported the development of a therapeutic candidate. The term "AI-discovered drug" should be accompanied by a transparent account of the development process and the specific contributions supported by available evidence[14,16,17].

## A Claim-Matched Framework for Evaluating Medical AI

Building on the abovementioned propositions, we translate the conceptual principles into an operational framework for selecting and interpreting evidence according to the intended claim and its downstream consequences. The framework (Figure 2 and Table 3) integrates five complementary dimensions: technical validity, external validity, workflow validity, clinical or experimental utility, and lifecycle validity, providing a structured approach to identifying appropriate validation strategies across medical AI applications.

### Five complementary dimensions of evidence

Technical validity establishes whether model outputs accurately perform a defined task, while external validity assesses generalizability across patient populations, clinical settings, devices, and time. Workflow validity examines whether intended users can safely and effectively integrate AI outputs into clinical practice. Clinical or experimental utility evaluates whether the complete intervention achieves its intended outcomes, whereas lifecycle validity assesses whether performance and safety remain acceptable following deployment, system updates, and changes in operating conditions.

For example, an AI-based anatomical segmentation system may initially require validation of boundary accuracy and measurement reliability. When integrated into radiotherapy planning, the same system additionally requires evaluation of clinician interaction, treatment-plan acceptability, and dosimetric consequences[20,27,28]. If subsequently incorporated into automated treatment delivery, its validation must extend to physical safety, operational reliability, and recovery mechanisms. Thus, the evidence required evolves with the system's intended use and permitted actions, even when the underlying model remains unchanged.

### Matching validation strategies to intended claims

Importantly, this framework is not intended as a rigid hierarchy of evidence or a universal requirement for randomized trials. The appropriate evaluation strategy depends on the nature and consequences of the claim. Measurement claims may be substantiated through agreement, reliability, and responsiveness studies, whereas claims of patient benefit generally require comparative designs capable of estimating intervention effects. Autonomous physical-control applications necessitate staged safety and recovery testing before clinical exposure, while molecular discovery claims require experimental synthesis and biological validation before therapeutic conclusions can be drawn. The most informative study is therefore one designed to critically test the specific claim being advanced, with evaluation methods matched to the intended use and associated risks.

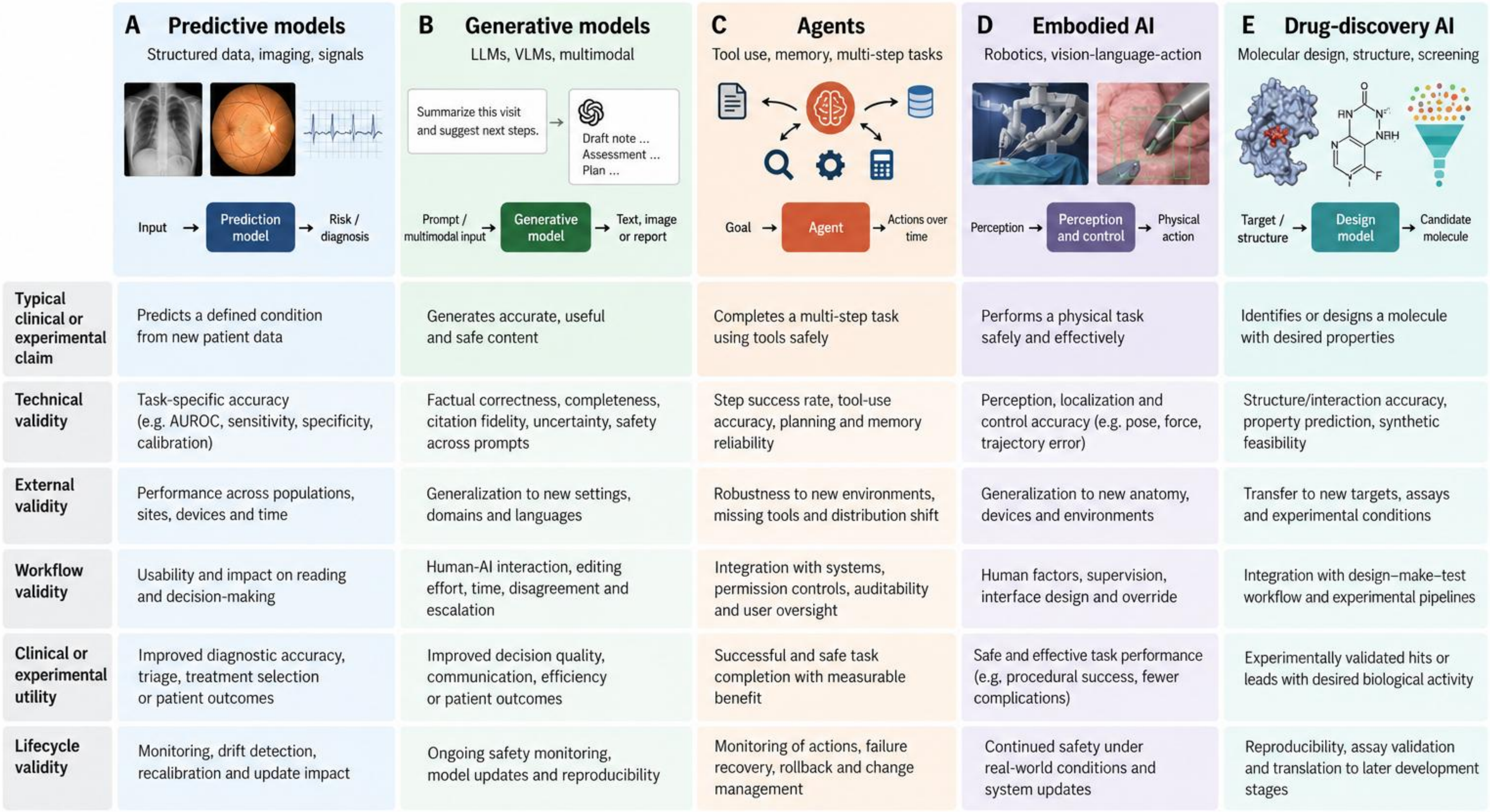

| | **A Predictive models**<br>Structured data, imaging, signals | **B Generative models**<br>LLMs, VLMs, multimodal | **C Agents**<br>Tool use, memory, multi-step tasks | **D Embodied AI**<br>Robotics, vision-language-action | **E Drug-discovery AI**<br>Molecular design, structure, screening |
| --- | --- | --- | --- | --- | --- |
| **Typical clinical or experimental claim** | Predicts a defined condition from new patient data | Generates accurate, useful and safe content | Completes a multi-step task using tools safely | Performs a physical task safely and effectively | Identifies or designs a molecule with desired properties |
| **Technical validity** | Task-specific accuracy (e.g. AUROC, sensitivity, specificity, calibration) | Factual correctness, completeness, citation fidelity, uncertainty, safety across prompts | Step success rate, tool-use accuracy, planning and memory reliability | Perception, localization and control accuracy (e.g. pose, force, trajectory error) | Structure/interaction accuracy, property prediction, synthetic feasibility |
| **External validity** | Performance across populations, sites, devices and time | Generalization to new settings, domains and languages | Robustness to new environments, missing tools and distribution shift | Generalization to new anatomy, devices and environments | Transfer to new targets, assays and experimental conditions |
| **Workflow validity** | Usability and impact on reading and decision-making | Human-AI interaction, editing effort, time, disagreement and escalation | Integration with systems, permission controls, auditability and user oversight | Human factors, supervision, interface design and override | Integration with design–make–test workflow and experimental pipelines |
| **Clinical or experimental utility** | Improved diagnostic accuracy, triage, treatment selection or patient outcomes | Improved decision quality, communication, efficiency or patient outcomes | Successful and safe task completion with measurable benefit | Safe and effective task performance (e.g, procedural success, fewer complications) | Experimentally validated hits or leads with desired biological activity |
| **Lifecycle validity** | Monitoring, drift detection, recalibration and update impact | Ongoing safety monitoring, model updates and reproducibility | Monitoring of actions, failure recovery, rollback and change management | Continued safety under real-world conditions and system updates | Reproducibility, assay validation and translation to later development stages |

**Figure 2: Claim-matched evaluation framework for medical AI.** Five major model families are shown with example inputs and outputs (top row) and the key evaluation dimensions for each (rows). The same foundation model may support multiple roles across columns. The strength and type of evidence required should match the intended claim and potential consequences, rather than the model category.

**Table 3: Claim-matched evidence framework for evaluating medical AI.** Five complementary evidence dimensions are presented alongside their key evaluation questions, representative validation approaches, and remaining evidentiary gaps. The framework guides the selection and interpretation of evidence according to the intended claim, operational context, and potential consequences rather than prescribing a universal hierarchy of study designs.

| Evidence dimension | Key evaluation question | Representative validation approaches | What remains unproven |
| --- | --- | --- | --- |
| Technical validity | Does the AI system reliably produce accurate outputs for its intended task? | Reference-standard testing; task-specific performance metrics; calibration, robustness, and failure analysis | Generalizability to new populations, settings, or workflows; downstream clinical utility |
| External validity | Does model performance generalize across relevant populations, institutions, devices, and time? | Independent external validation; multisite and temporal testing; subgroup and distribution-shift analysis | Safe and effective integration into clinical workflows; impact on decisions and outcomes |
| Workflow validity | Can intended users safely and effectively incorporate AI outputs into clinical or experimental workflows? | Prospective silent and assisted-use evaluations; human factors and usability testing; error detection, intervention, and workflow-efficiency assessments | Improvement in patient, healthcare delivery, or experimental outcomes attributable to the intervention |
| Clinical or experimental utility | Does the complete AI-enabled intervention improve the intended clinical or experimental outcome? | Appropriately controlled comparative studies; pragmatic or randomized trials where warranted; prospective design-make-test studies with experimental confirmation | Sustained effectiveness, safety, and reliability following deployment or system modifications |
| Lifecycle validity | Does the deployed system maintain acceptable performance, safety, and utility over time? | Post-deployment surveillance; drift and subgroup monitoring; incident analysis; predefined revalidation, corrective-action, and rollback procedures | Continued validity under changes beyond the evaluated operating conditions or system configuration |

*The framework synthesizes established principles of AI evaluation, reporting, and clinical translation[7,8,35–37,55,56]. It represents an interpretive synthesis, rather than a formally validated risk-classification instrument or regulatory standard.*

### Reporting standards, fairness, and uncertainty

Established reporting guidelines provide an important foundation for transparent and reproducible medical AI research but should not be conflated with evidence of clinical effectiveness. TRIPOD+AI supports the reporting of clinical prediction models, PROBAST+AI facilitates risk-of-bias and applicability assessment, CLAIM addresses medical imaging studies, DECIDE-AI guides early-stage clinical evaluation, CONSORT-AI supports reporting of AI intervention trials, and TRIPOD-LLM provides guidance for studies involving large language models[7,8,35–37,55]. Although these frameworks strengthen methodological transparency and critical appraisal, adherence alone does not establish model accuracy, clinical utility, fairness, or safety. Such claims require direct empirical evaluation against appropriate endpoints.

Fairness, uncertainty, and monitoring should likewise be evaluated in relation to their effects on clinical decisions and patient outcomes. Aggregate performance metrics may conceal systematic underdiagnosis in specific patient subgroups, particularly when prediction targets reflect underlying inequalities in healthcare access or expenditure[57,58]. Uncertainty estimates become clinically meaningful when they inform abstention, additional review, or escalation, while drift detection supports safety only when predefined thresholds trigger investigation, revalidation, suspension, or rollback. Similarly, human oversight should be assessed through demonstrable intervention capabilities rather than assumed to provide protection solely through clinician involvement.

## Lifecycle Evidence and Governance

Post-deployment monitoring should be established before clinical implementation to ensure that model performance and safety remain acceptable throughout the system lifecycle.

### Post-deployment monitoring and model updates

Monitoring should encompass input quality, missing data, patient case mix, output distributions, calibration, subgroup performance, clinician responses, and downstream outcomes[56]. These indicators provide complementary information: changes in input distributions may signal potential performance degradation, whereas evaluating labeled outcomes is necessary to determine whether predictive accuracy has deteriorated. Monitoring protocols should therefore specify assessment frequency, alert thresholds, responsible personnel, and predefined corrective actions. Without actionable response mechanisms, monitoring may identify changes without adequately mitigating associated risks.

Effective change management must also distinguish routine system modifications from changes that materially alter the evaluated intervention. Adjustments to decision thresholds, imaging protocols, foundation models, or tool-access permissions may each affect the model-workflow-use configuration and its associated risks. Revalidation requirements should therefore reflect the scope and consequences of each modification, incorporating regression testing for established capabilities, external validation when deployment populations change, and prospective assessment when clinical decisions or user interactions may be affected. Rollback procedures should be technically feasible, operationally tested, and clearly documented to ensure that identified failures can be addressed promptly.

### Accountability and human oversight

Finally, responsible governance requires clearly defined accountability across the AI lifecycle. Developers are responsible for documenting model development, limitations, and update behavior; healthcare organizations oversee system integration, access controls, and local monitoring; clinicians provide contextual judgment and appropriate supervision; and regulatory or oversight bodies establish applicable assurance requirements. Although these responsibilities overlap, effective human oversight requires sufficient information, time, authority, and operational capacity to intervene when necessary. Governance frameworks should explicitly define who can suspend system use, how incidents are investigated, how potentially affected patients are identified, and what evidence is required before deployment resumes. Ultimately, lifecycle validity should be demonstrated through sustained operational performance, effective risk management, and continued alignment between the deployed system and its intended clinical use.

## Research Priorities and Recommendations

Future medical AI research should move beyond broad calls for larger datasets toward targeted, claim-matched evaluations that establish clinical and translational value. Predictive imaging studies should assess complete cases at clinically relevant thresholds and quantify the impact of model outputs on downstream decisions. Studies involving large language models (LLMs) and vision-language models (VLMs) should evaluate integrated human-AI workflows against appropriate clinical comparators, measuring residual errors, correction effort, decision quality, time efficiency, and escalation. Agentic systems require systematic testing of permission violations, corrupted retrieval, and workflow interruptions before clinical deployment, while embodied AI demands staged perturbation testing with clearly defined safety boundaries and recovery mechanisms. Drug-discovery studies should prioritize prospective design–make–test experiments, blinded confirmatory assays, and transparent reporting of all nominated candidates, including unsuccessful outcomes.

To improve reproducibility and facilitate evidence synthesis, we recommend three complementary reporting practices. First, studies should define their primary claim using explicit, measurable endpoints. Second, AI interventions should be characterized through their complete model-workflow-use configuration, including model version, intended users, interfaces, permitted actions, and fallback mechanisms. Third, conclusions should distinguish the strongest outcome supported by empirical evidence from subsequent claims requiring further validation. Collectively, these practices would reduce overinterpretation of technical performance, strengthen cross-study comparability, and establish more transferable evidence across evolving AI technologies.

## Scope and Limitations

This critical narrative review synthesizes representative evidence across predictive, generative, agentic, embodied, and drug-discovery AI, emphasizing clinical relevance, translational validity, and evaluation requirements. The literature was selected to highlight established advances, emerging applications, and key validation challenges, rather than provide an exhaustive or systematic assessment. Accordingly, differences in evidence maturity across AI domains should be considered when interpreting the findings. The proposed five propositions and claim-matched evaluation framework represent a conceptual synthesis intended to guide research design and critical appraisal, rather than a formally validated assessment tool or regulatory standard.

## Conclusion

The clinical and translational value of medical AI should be assessed according to its intended use, downstream consequences, and strength of supporting evidence. Predictive models require task-specific and downstream validation; LLMs and VLMs demand assessment of integrated human-AI interactions; agentic and embodied systems necessitate rigorous safety, perturbation, and recovery testing; and drug-discovery applications require prospective experimental confirmation. Across these domains, demonstrating technical capability remains distinct from establishing meaningful clinical or experimental value. The proposed claim-matched framework provides a unified approach to bridging this gap, guiding future research toward evaluations that substantiate real-world utility, support responsible implementation, and advance evidence-based medical AI.

## Author contributions

Y.G. and W.L. contributed equally to this work as co-first authors. Y.G. and W.L. conceptualized the review, performed the literature search, synthesized the existing literature, and drafted the manuscript. Z.Z. assisted with literature screening, table/figure formatting, and proofreading the manuscript. R.Y. supervised the study, critically revised the manuscript for overarching narrative and intellectual content, and approved the final version for publication. All authors have read and agreed to the published version of the manuscript.

## Data availability

Not Applicable.

## Competing interests

The authors declare no competing interests.

## Funding

No funding support was received for this work.

## Clinical trial number

Clinical trial number: not applicable.

## Ethics and consent declarations

Ethics, Consent to Participate, and Consent to Publish declarations: not applicable.

## Declaration on AI use

During the preparation of this manuscript, ChatGPT (OpenAI) was used to assist with language editing and identifying potentially relevant literature. All AI-assisted outputs were reviewed by the authors, who retain full responsibility for the accuracy and integrity of the final manuscript.